\pdfoutput=1
\documentclass[10pt,twocolumn,letterpaper]{article}
\usepackage[pagenumbers]{cvpr}
\usepackage{currfile} %

\usepackage{caption} %
\usepackage{microtype}

\expandafter\ifx\csname iflatexml\endcsname\relax\expandafter\newif\csname iflatexml\endcsname\fi
\iflatexml
\definecolor{accent}{HTML}{861F41}

\newcommand{\affiliations}[1]{}
\newcommand{\projectpage}[1]{}

\else
\usepackage{cuted}
\usepackage{tcolorbox}
\definecolor{titlebox}{HTML}{e4f0ef}
\definecolor{accent}{HTML}{861F41}
\IfFileExists{SourceSans3-Bold-tlf-ot1.tfm}{%
\pdfmapline{=SourceSans3-Bold-tlf-ot1 SourceSans3-Bold "AutoEnc_gjrb6nmy77onppa5rlasmreh5d ReEncodeFont" <[a_gjrb6n.enc <SourceSans3-Bold.pfb}
\pdfmapline{=SourceSans3-Regular-tlf-ot1 SourceSans3-Regular "AutoEnc_gjrb6nmy77onppa5rlasmreh5d ReEncodeFont" <[a_gjrb6n.enc <SourceSans3-Regular.pfb}
\DeclareFontFamily{OT1}{arxivsans}{}
\DeclareFontShape{OT1}{arxivsans}{m}{n}{<-> SourceSans3-Regular-tlf-ot1}{}
\DeclareFontShape{OT1}{arxivsans}{b}{n}{<-> SourceSans3-Bold-tlf-ot1}{}
\DeclareFontShape{OT1}{arxivsans}{bx}{n}{<-> ssub * arxivsans/b/n}{}

}{%
  \usepackage{sourcesanspro}
  
}

\newcommand{\WorldShop}{WorldShop}
\newcommand{\WorldPlay}{WorldPlay~1.5}

\newcommand{\memory}{\mathbf{z}}
\newcommand{\views}{\mathbf{F}}
\newcommand{\panorama}{\mathbf{P}}
\newcommand{\editmask}{\mathbf{M}}
\newcommand{\framemask}{\boldsymbol{\alpha}}
\newcommand{\rotation}{\mathbf{R}}
\newcommand{\intrinsics}{\mathbf{K}}
\newcommand{\direction}{\boldsymbol{\omega}}
\newcommand{\framecoord}{\mathbf{u}}
\newcommand{\visible}{\mathcal{V}}
\newcommand{\touched}{\mathcal{T}}
\newcommand{\framegroup}{\mathcal{I}}
\newcommand{\observed}{\Omega_{\mathrm{obs}}}
\newcommand{\worldmodel}{\mathcal{W}_{\theta}}

\newcommand{\reproject}{\Pi}
\DeclareMathOperator{\Enc}{Enc}
\DeclareMathOperator{\Dec}{Dec}
\DeclareMathOperator{\SO}{SO}
\DeclareMathOperator{\proj}{proj}

\usepackage{environ}
\newcommand{\acksection}{\section*{Acknowledgments and Disclosure of Funding}}
\NewEnviron{ack}{%
  \acksection
  \BODY
}

\usepackage{algorithm}
\usepackage{algorithmic}
\usepackage[pagebackref,breaklinks,colorlinks,allcolors=accent]{hyperref}
\usepackage[dotinlabels]{titletoc}
\title{WorldShop: Training-Free Scene Editing for Interactive World Models}
\author{Kiymet Akdemir \qquad Yusuf Dalva \qquad Pinar Yanardag\\
Virginia Tech\\
  \texttt{\href{https://worldshop-edit.github.io}{worldshop-edit.github.io}}
}

\begin{document}
\twocolumn[{%
\renewcommand\twocolumn[1][]{#1}%
\maketitle
\begin{center}
  \captionsetup{type=figure}
  \includegraphics[width=\textwidth]{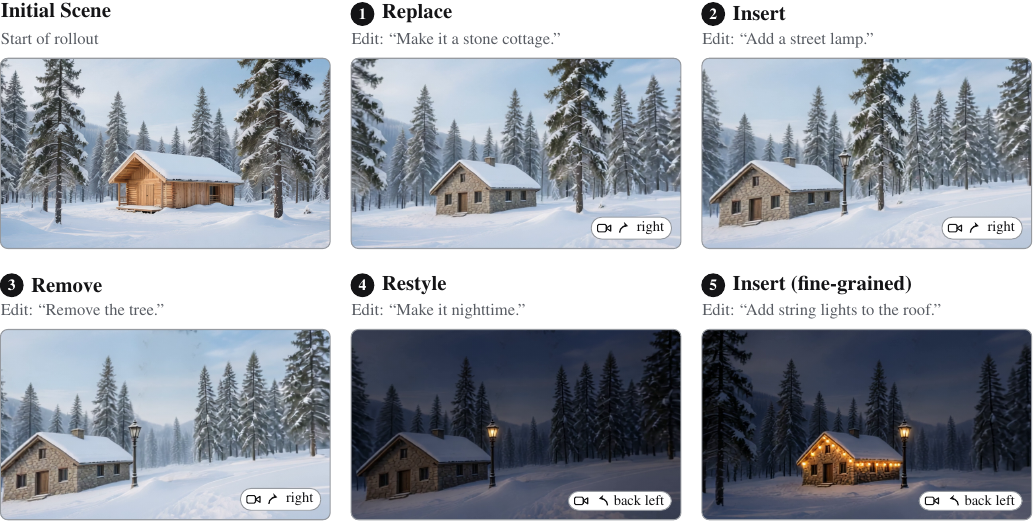}
  \captionof{figure}{\textbf{\texttt{WorldShop} lets users edit scenes in interactive worlds by rewriting the world model’s memory.} Starting from the initial scene, five edits are issued during a single rollout: (1) the wooden cabin becomes a stone cottage, (2) a street lamp is added, (3) the pine tree behind the lamp is removed, (4) the scene is changed to night, and  (5) string lights are added along the roofline. Each edit is applied on top of the earlier ones and carries forward: the cottage and lamp remain, and the tree stays removed, as the camera pans right (1–3) and then back left (4–5). \textit{Camera icons show the navigation command for each view.}}
  \label{fig:teaser}
\end{center}%
}]
\begin{abstract}
Autoregressive world models turn a single reference image into an explorable environment, generating unseen content chunk by chunk as the user navigates. However, while these models allow users to control how a world is explored, revising content that has already been generated remains challenging. Existing approaches either require specialized training or rely on offline editing pipelines that disrupt interactive generation. We introduce WorldShop, a training-free framework for in-rollout world editing, enabling persistent modifications to previously generated content during ongoing exploration. Our key insight is to treat the model's context memory as the editing interface. WorldShop projects overlapping memory observations into a unified panorama, applies the requested edit, and synchronizes the changes across the stored latent history. The updated memory then guides subsequent generations through the model's existing autoregressive retrieval mechanism, allowing edits to persist across camera motion and revisits. Without requiring additional training or architectural modifications, WorldShop supports object replacement, insertion, removal, and restyling guided by text or reference images. Experiments demonstrate substantial improvements over existing baselines, achieving 97.0\% local and 99.0\% global edit success, compared with 80.0\% and 38.0\% for the strongest baseline, respectively.
\end{abstract}

\section{Introduction}
\label{sec:intro}
Interactive world models are transforming visual generation from passive video synthesis into environments that users can actively explore. Given a single reference image, autoregressive video models generate an explorable world chunk by chunk, responding to camera actions as the user navigates~\cite{sun2025worldplay, bruce2024genie, decart2024oasis}. As the camera moves beyond the initial view, the model generates unseen parts of the environment from its learned priors, producing coherent scenes that can be revisited from different viewpoints. This capability opens new possibilities for gaming, embodied-agent training, synthetic data generation, and immersive content creation.

Yet the ability to explore a generated world does not imply the ability to change it. Consider the snowy scene in Fig.~\ref{fig:teaser}: a user explores the environment and encounters a wooden cabin, but decides they would prefer a stone cottage, a street lamp beside it, and the removal of a nearby tree. These changes concern content the model has already generated, rather than what it should generate next. Simply modifying the current view is insufficient, as the model's stored observations may still contain the original objects, causing them to reappear when the camera turns away and returns. Conventional video-editing methods~\cite{tokenflow2023, liu2024video, ku2024anyv2v} operate on rendered sequences rather than the internal state that drives ongoing generation. This motivates the need for a training-free approach to in-rollout editing: revising previously generated content during exploration while ensuring that changes remain consistent across viewpoints and persist as the user continues to navigate and modify the world.

Achieving persistent in-rollout editing presents three key challenges. First, autoregressive world models rely on stored observations to maintain consistency across generation, so modifying only the current view can create contradictions with previously generated content retained in memory. Second, the same scene elements may appear in multiple observations from different viewpoints, requiring edits to be propagated consistently across these views while preserving unrelated content. Third, editing must remain compatible with interactive generation, without requiring model retraining or costly per-edit optimization of the world model. Addressing these challenges requires a mechanism that can efficiently and consistently revise the model's stored memory, allowing subsequent generation to reflect the requested changes.

In this paper, we introduce \texttt{WorldShop}, a training-free framework for in-rollout editing of autoregressive world models. Much like ``\textit{Photoshopping}'' an image, \texttt{WorldShop} enables users to modify generated worlds, with the crucial distinction that edits persist beyond a single view as users continue to explore. Our key idea is to treat the model's stored context memory as the \textit{editing interface}, rather than modifying individual generated frames in isolation. Specifically, \texttt{WorldShop} decodes the stored latent history and projects overlapping observations into a unified memory panorama, providing a shared visual representation in which edits can be applied consistently across viewpoints. A text- or image-guided edit is performed on this panorama, and the resulting changes are reprojected onto the corresponding memory frames. We then compute the edit-induced changes in latent space and write them back into the model's stored memory, without retraining or modifying the underlying architecture. As generation continues, the model's existing autoregressive memory retrieval conditions future frames on this updated history, allowing edits to persist as the camera moves away and returns. In this way, \texttt{WorldShop} enables users to replace, insert, remove, and restyle previously generated content during ongoing exploration (Fig.~\ref{fig:teaser}).

We evaluate \texttt{WorldShop} on a set of diverse editing cases, comparing against existing world models. \texttt{WorldShop} achieves 97.0\% and 99.0\% edit success on local and global edits, respectively, compared with 80.0\% and 38.0\% for the strongest baseline. Importantly, these improvements persist as the camera moves away and returns, with 95.0\% and 97.0\% success on revisited views. Our user study further demonstrates a preference for \texttt{WorldShop} in both editing fidelity and perceived visual quality. Our main contributions are:

\begin{itemize}
    \item We propose the first \textbf{training-free world editing} method, enabling previously generated content to be revised during ongoing exploration while maintaining consistency across viewpoints and persistence across revisits. Our method synchronizes edits across overlapping observations through a unified panorama and writes the resulting changes into the model's latent memory, allowing them to propagate through its autoregressive retrieval mechanism.

    \item We demonstrate that \texttt{WorldShop} supports diverse editing operations, including object replacement, insertion, removal, and restyling, guided by text or reference images. 

 \item We show the generalizability of \texttt{WorldShop} across two world-model backbones, achieving substantial improvements in edit success and persistence over existing approaches, with strong user preferences for editing fidelity and visual quality.
 \end{itemize}

\section{Related Work}
\label{sec:related}

\begin{figure*}[t]
    \centering
    \includegraphics[width=\textwidth]{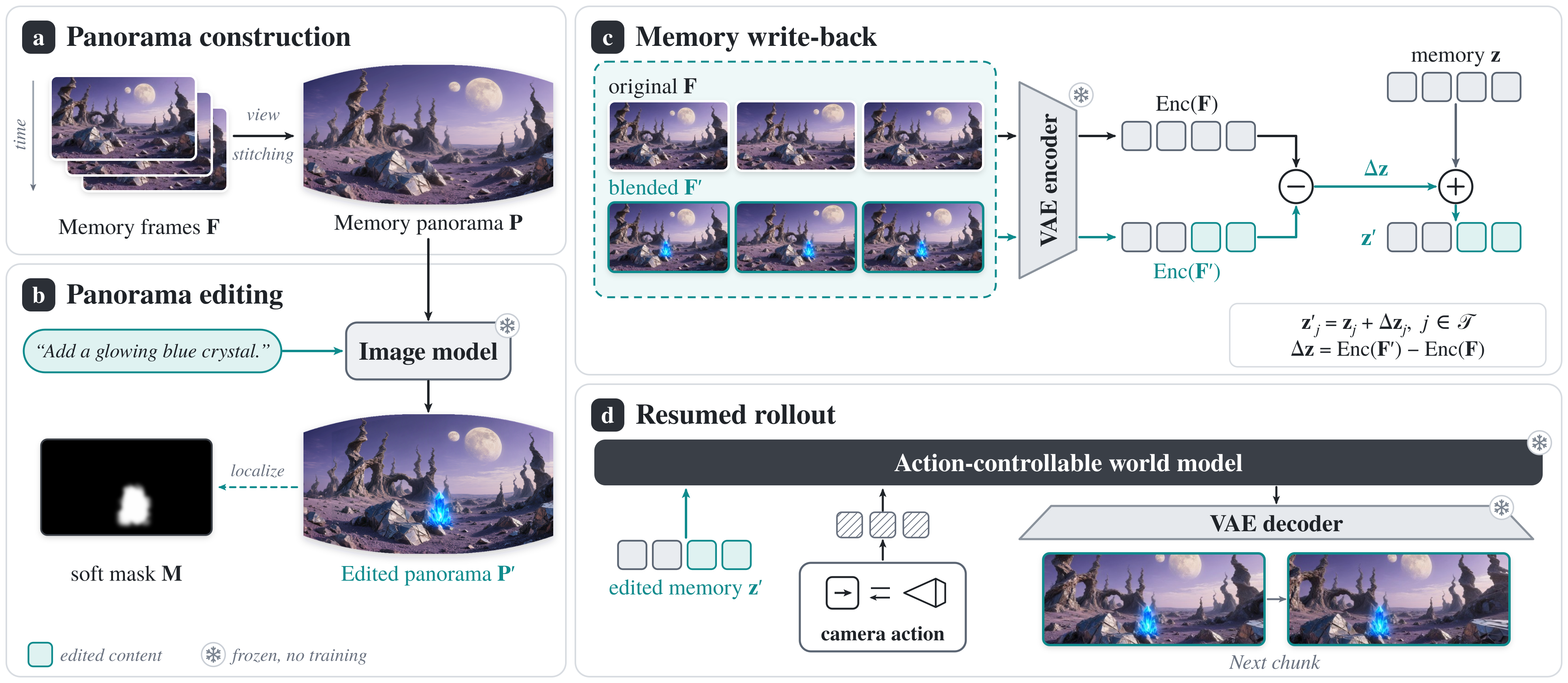}
    \caption{
        \textbf{WorldShop edits the memory used for continued world generation.}
        (a) Decoded memory views $\views$ are stitched into a shared
        panorama $\panorama$.
        (b) An image model applies the user's instruction to produce
        $\panorama'$, while a soft mask $\editmask$ selects the changes
        for write-back.
        (c) Reprojection and masked blending produce edited memory
        views $\views'$. The VAE encoding difference
        $\Delta\memory=\Enc(\views')-\Enc(\views)$ is added to the
        touched latent slices $\touched$.
        (d) The action-controllable world model resumes generation
        with pose-aligned retrieval from the updated memory.
    }
    \label{fig:framework}
\end{figure*}

\noindent \textbf{Video synthesis with diffusion models.}
Diffusion models \cite{ho2020denoising, song2020score} underpin modern visual generation. Video diffusion \cite{ho2022video} was made efficient by operating in compressed latent spaces \cite{rombach2022high, blattmann2023stable, guo2023animatediff} and scaled with Diffusion Transformers \cite{peebles2023scalable}, with large-scale systems producing high-quality but non-interactive clips \cite{yang2024cogvideox, wan2025wan, kong2024hunyuanvideo}. Autoregressive approaches extend duration by generating video sequentially \cite{yan2021videogpt, kim2024fifo, henschel2025streamingt2v}, using per-frame noise levels \cite{chen2024diffusion} or training on the model's own generations \cite{huang2025self} to reduce long-horizon error accumulation. Closest in spirit to our goal, text-guided video editing \cite{qi2023fatezero, ceylan2023pix2video, liu2024video, tokenflow2023, ku2024anyv2v} steers diffusion priors toward targeted modifications, but operates offline on a completed sequence and therefore cannot modify a live, navigable rollout or write changes into a model's memory.

\noindent \textbf{Interactive world models.}
Interactive world models couple video generation with user actions, producing coherent streams that respond to control. Early action-conditioned generators operated in narrow game domains with small action vocabularies and short horizons \cite{bruce2024genie, decart2024oasis, yu2025gamefactory}; later work broadened both the interface and the setting, introducing multimodal control \cite{che2024gamegen} and open-world exploration \cite{mao2025yume}. Recent architectures, including WorldPlay~1.5~\cite{sun2025worldplay, zhang2026worldplay2}, Matrix-Game~\cite{zhang2025matrix, he2025matrix, qian2026matrix}, Zing-0.5~\cite{chen2026zing}, and Hy-Nomas~\cite{chen2026hy}, enable real-time, action-conditioned exploration over extended horizons. These interfaces steer \emph{what is generated next}; none of them revises what the model has already generated. EditWorld~\cite{liao2026precise} supports streaming world modifications, but requires specialized attention mechanisms and model-specific supervised training. \texttt{WorldShop} instead offers a training-free, plug-and-play alternative that directly revises the stored latent memory.

\noindent \textbf{Memory and long-horizon consistency.}
Autoregressive world models condition each chunk on a limited context, so content leaving it is forgotten. A line of work adds longer-term memory: external memory banks \cite{xiao2025worldmem}, surfel-indexed view memory \cite{li2025vmem}, 3D patch memory \cite{qian2026matrix}, and pose-based retrieval of past frames \cite{yu2025context, sun2025worldplay}. LongLive \cite{yang2025longlive} lets a new prompt take effect mid-generation, but only shapes future content. These methods are designed to preserve what has been generated, not to revise it; \texttt{WorldShop} instead treats the context memory itself as the editing interface.

\section{Method}
\label{sec:method}

Given a user instruction, \texttt{WorldShop} enables persistent editing of previously generated content by directly modifying the observations stored in an autoregressive world model's memory. As illustrated in Fig.~\ref{fig:framework}, our framework consists of three main steps: (1) constructing a unified panorama from overlapping memory observations, (2) applying the requested edit in this shared visual space, and (3) propagating the changes back into the model's latent memory. The world model then resumes generation conditioned on the updated history, without requiring any changes to its parameters or architecture.

\subsection{Memory and Editing Objective}
\label{sec:setup}

We build on \WorldPlay{}~\cite{sun2025worldplay}, an action-controllable world model $\worldmodel$ with fixed parameters $\theta$ that generates video autoregressively in chunks. Each chunk is conditioned on past latent observations retrieved based on camera poses and recent temporal context, as well as the first frame's image latent and visual features. At an edit boundary, let $\memory=(\memory_0,\ldots,\memory_{n-1})$ denote the stored denoised latent history, where $\memory_j$ is one temporal latent slice. This history allows generation at a revisited pose to depend on observations recorded before the current view.

Given an edit request $e$, specified through text and/or a reference image, our goal is to update $z$ so that subsequent generation reflects the requested change while preserving the surrounding scene. Editing the displayed frame alone leaves the history available to retrieval unchanged. To expose this history to an image model, we decode it into $N$ ordered frames,
\[
\views=\Dec(\memory)=(\views_0,\ldots,\views_{N-1}),
\]
where $\Enc$ and $\Dec$ denote the frozen variational autoencoder (VAE) encoder and decoder. We denote the edited frame sequence by $\views'$ and the updated latent history by $\memory'$.

\subsection{Panorama Construction and Editing}
\label{sec:panorama}

Since the same scene region may appear in multiple memory frames from different viewpoints, we construct a unified panorama that provides a shared visual space for applying edits consistently across these observations (Fig.~\ref{fig:framework}(a)). The edited panorama is then used to update the corresponding observations in the model's latent memory.

To align the memory frames, we estimate camera rotations from the decoded observations, as the actual camera motion may differ from the commanded actions. Specifically, we use SIFT correspondences~\cite{lowe2004distinctive} to estimate homographies between consecutive frames and recover relative camera rotations, which are composed with respect to the first frame~\cite{brown2007automatic}. We retain the yaw components of these rotations and assume a shared camera center. The estimated rotations are used only for panorama construction and reprojection, while the world model continues to use its original camera-pose conditioning.

Let $\rotation_i\in\SO(3)$ be frame $i$'s estimated camera-to-world rotation and $\intrinsics$ the camera intrinsics in pixels.
A viewing direction $\direction\in\mathbb{S}^{2}$ maps to pixel $\framecoord_i(\direction)=\proj(\intrinsics\rotation_i^{\top}\direction)$, where $\proj$ divides the first two coordinates by the third.
Let $\visible(\direction)$ index frames where this direction falls within the camera's view.
For observed directions $\observed=\{\direction:\visible(\direction)\neq\varnothing\}$, we construct the memory panorama by taking a weighted average of the corresponding pixels:
\begin{equation}
    \panorama(\direction)=
    \frac{\sum_{i\in\visible(\direction)}w_i(\direction)\,
    \views_i\!\left(\framecoord_i(\direction)\right)}
    {\sum_{i\in\visible(\direction)}w_i(\direction)}.
    \label{eq:panorama}
\end{equation}

The weights $w_i(\direction)=(\phi_i(\direction)+10^{-3})^{64}$ use a feathering function $\phi_i\in[0,1]$ that is one at the center of frame $i$ and zero at its border. The high exponent~\cite{szeliski2023creating} lets the most central view dominate, reducing ghosting from slight misalignment. $\views_i(\framecoord_i(\direction))$ is sampled bilinearly.

Given an edit instruction $e$, we use a frozen image-editing model to transform the panorama $\panorama$ into an edited panorama $\panorama'$ (Fig.~\ref{fig:framework}(b)). Specifically, we crop the observed region of the panorama, apply the requested edit, and map the resulting image back to its original location. Any pixels filled solely to prepare the model input remain marked as unobserved, ensuring that only previously observed regions are considered for subsequent memory updates.

We use a soft mask $\editmask$ to control which changes are transferred to memory. Its values range from zero, which preserves the original content, to one, which fully applies the edit. For global edits, the mask covers the entire observed region. For local edits, Grounding DINO~\cite{liu2023grounding} locates the target in the edited panorama for insertion, in the original panorama for removal, and in both panoramas for replacement. Pixel differences between  original and edited panoramas within the detected boxes identify the changed regions. For replacement and removal, we additionally include the full original-object boxes to prevent remnants of the original content. Finally, we expand and smooth the mask boundaries to accommodate small alignment errors, restricting the resulting mask to observed pixels.

\begin{figure*}[!t]
    \centering
    \includegraphics[width=\linewidth]{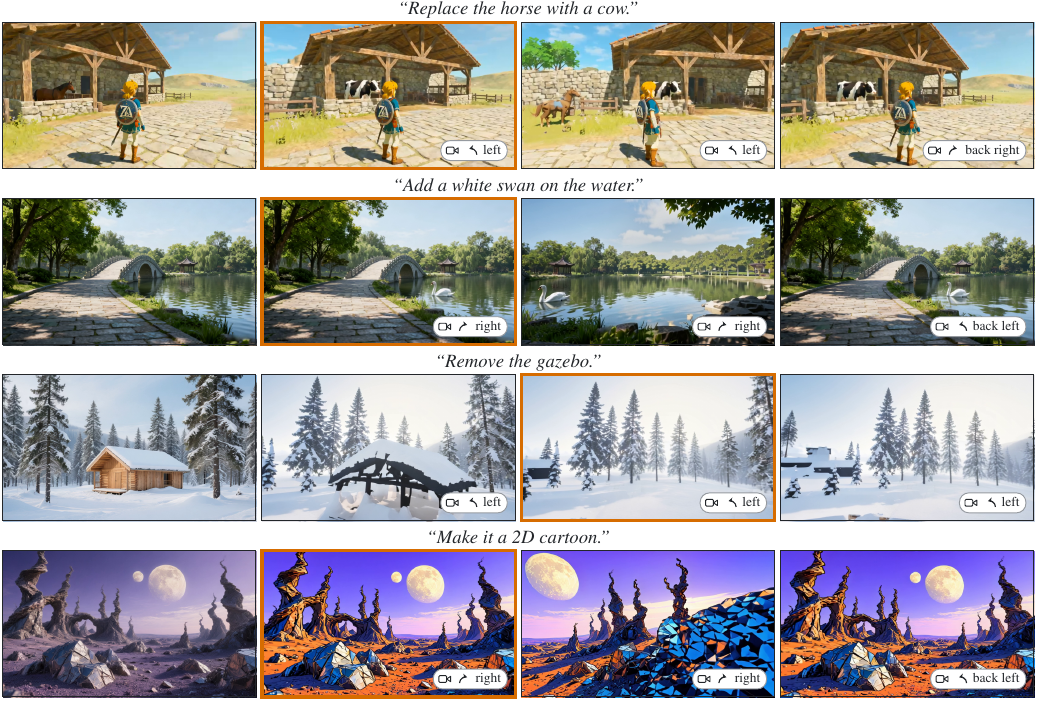}
    \caption{\textbf{WorldShop retains scene edits across changing viewpoints.}
    Rows show object replacement, insertion, removal,
    and global restyling, from top to bottom. Each row presents
    the initial scene followed by sampled views from a rollout
    with the quoted editing instruction. Orange borders mark
    the first view in which the requested edit is visible.
    Camera icons indicate navigation actions. In the sequences
    with a return, the edited content remains visible
    when the camera turns back. See supplementary material for full videos.}
    \label{fig:quali_samples}
\end{figure*}

\subsection{Memory Write-Back}
\label{sec:write-back}

To propagate the edits consistently across the stored observations, we reproject the edited panorama into each memory frame using the same camera rotations and intrinsics employed during panorama construction.  Let $\reproject_i$ map a panorama into frame $i$'s view. Applying this mapping to both the edited panorama and the edit mask gives
\begin{equation}
    \begin{gathered}
        \widehat{\views}_i = \reproject_i(\panorama'),
        \qquad \framemask_i = \reproject_i(\editmask),\\
        \views'_i = (1-\framemask_i)\odot\views_i
        +\framemask_i\odot\widehat{\views}_i.
    \end{gathered}
    \label{eq:frame-blend}
\end{equation}
$\widehat{\views}_i$ is the edited view and $\framemask_i$ controls how it is blended with the original frame $\views_i$. The operator $\odot$ multiplies corresponding pixel values, applying the same mask to each color channel. Pixels with zero mask value remain unchanged in $\views'_i$.

We next transfer these frame changes to the stored latent memory. Replacing the memory with $\Enc(\views')$ would introduce changes from VAE re-encoding as well as from the edit. Instead, we use the VAE encoder $\Enc$ to encode both the original and edited frame sequences, then add the difference to the existing memory (Fig.~\ref{fig:framework}(c)). We apply this update only to latent slices affected by the edit. Let $\framegroup_j$ contain the video-frame indices assigned to latent slice $j$ by the VAE's temporal compression. A slice is selected if any associated frame has a mask value above the threshold $\varepsilon$:
\begin{equation}
    \touched=\left\{j:
    \max_{i\in\framegroup_j}\max_{\mathbf{u}}
    \framemask_i(\mathbf{u})>\varepsilon
    \right\},
    \label{eq:touched}
\end{equation}
where $\mathbf{u}$ indexes pixels within a frame. We then update memory as
\begin{equation}
    \begin{aligned}
        \Delta\memory &= \Enc(\views')-\Enc(\views),\\
        \memory'_j &=
        \begin{cases}
            \memory_j+\Delta\memory_j, & j\in\touched,\\
            \memory_j, & j\notin\touched.
        \end{cases}
    \end{aligned}
    \label{eq:latent-update}
\end{equation}
Adding the encoding difference preserves the existing difference between each stored latent and the encoding of its corresponding frames. Unselected slices remain unchanged. The first frame also provides two additional inputs to the generator: visual features that the model attends to at every generation step, and an image encoding attached to the first latent whenever that latent is included in context. When an edit affects the first frame, we recompute both inputs from $\views'_0$.

\subsection{Resumed Rollout and Sequential Edits}
\label{sec:resumed-rollout}

Generation resumes with the next ungenerated chunk. The model rebuilds its attention context from the updated latent history and retrieves memory using its existing camera-pose-based rule (Fig.~\ref{fig:framework}(d)). Whenever an updated slice is retrieved, its edited content becomes part of the model's context.   By default, we retain the original text prompt, memory retrieval rule, and sampler. For successive edits, we repeat panorama construction, image editing, and memory write-back at each requested chunk boundary. Each instruction acts on the current memory, which includes earlier edits and subsequent generation. Previously displayed frames remain in the recorded interaction history, while the updated memory guides future generation. Panorama processing, image-model inference, and the two VAE encodings run only when an edit is requested.

\section{Experiments}
\label{sec:experiments}

We evaluate \texttt{WorldShop} in interactive world editing, assessing edit fidelity, persistence, and scene preservation through qualitative comparisons, quantitative measurements, and ablation studies.

\begin{figure*}[t]
\centering
\includegraphics[width=\linewidth]{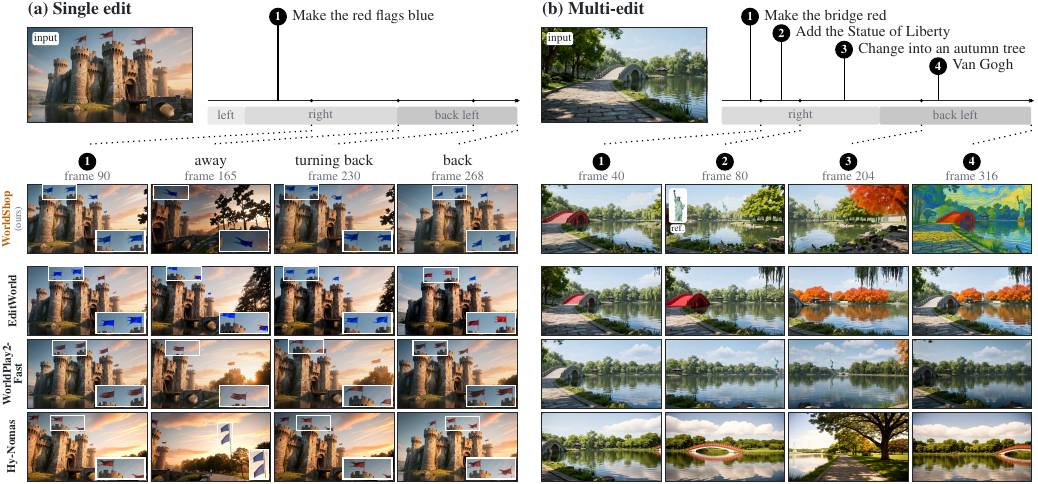}
\caption{\textbf{WorldShop retains edits on return and composes successive scene changes.} (a) Following ``Make the red flags blue,'' views are sampled during navigation and on return to the castle. WorldShop retains the blue flags, while the baselines show incomplete recoloring or reversion; insets magnify the flag regions. (b) Four instructions combine object insertion, modifications and global restyling. WorldShop's final view combines the red bridge with the requested Van Gogh-style appearance. The inset labeled ``ref.'' shows the statue reference. Timelines specify edit events and camera commands, while realized viewpoints differ across methods.}
\label{fig:qualitative-comparison}
\end{figure*}

\begin{table*}
\centering
\small
\setlength{\tabcolsep}{4pt}
\begin{tabular*}{\textwidth}{@{\extracolsep{\fill}}l ccc ccc cc@{}}
\toprule
 & \multicolumn{3}{c}{Local edits (100)} & \multicolumn{3}{c}{Global edits (100)} & \multicolumn{2}{c}{Quality (local)} \\
\cmidrule(lr){2-4} \cmidrule(lr){5-7} \cmidrule(lr){8-9}
Method & After$\uparrow$ & Back$\uparrow$ & LPIPS$\downarrow$ & After$\uparrow$ & Away$\uparrow$ & Back$\uparrow$ & Aes.$\uparrow$ & Img.$\uparrow$ \\
\midrule
No edit (WorldPlay~1.5 \cite{sun2025worldplay}, same seed) & 0.0 & 0.0 & -- & 3.0 & 3.0 & 4.0 & 0.697 & 0.696 \\
\midrule
WorldPlay~1.5 \cite{sun2025worldplay}, prompt only & 1.0 & 4.0 & \textbf{0.098} & 3.0 & 4.0 & 3.0 & \textbf{0.697} & 0.697 \\
EditWorld \cite{liao2026precise} & 80.0 & 86.0 & 0.413 & 38.0 & 74.0 & 75.0 & 0.686 & 0.691 \\
WorldPlay2-Fast \cite{zhang2026worldplay2} & 18.0 & 25.0 & 0.377 & 4.0 & 6.0 & 4.0 & 0.674 & 0.671 \\
Zing-0.5 \cite{chen2026zing} (same duration) & 6.0 & 5.0 & 0.200 & 3.0 & 4.0 & 3.0 & 0.690 & 0.694 \\
Zing-0.5 \cite{chen2026zing} (same angles) & 4.0 & 34.0 & 0.468 & 1.0 & 3.0 & 3.0 & 0.652 & 0.671 \\
Hy-Nomas \cite{chen2026hy} & 47.0 & 39.0 & 0.354 & 17.0 & 30.0 & 10.0 & 0.640 & 0.653 \\
\midrule
\textbf{WorldShop + WorldPlay~1.5 \cite{sun2025worldplay}} & \textbf{97.0} & \textbf{95.0} & 0.174 & \textbf{99.0} & \textbf{96.0} & \textbf{97.0} & 0.688 & 0.692 \\
\textbf{WorldShop + Matrix-Game~3.5 \cite{qian2026matrix}} & \textbf{97.0} & 94.0 & 0.199 & 95.0 & 75.0 & 82.0 & 0.685 & \textbf{0.700} \\
\bottomrule
\end{tabular*}
\caption{\textbf{Memory editing improves edit success while retaining the surrounding scene.} Results cover 100 local and 100 global cases along the prescribed camera trajectory. \emph{After}, \emph{Away}, and \emph{Back} are independent window-level success rates (\%); Back is not conditional retention. \emph{Away} is scored only for global edits. Local LPIPS measures Back-window discrepancy outside detected edit regions against each method's same-seed no-edit continuation. Aes./Img. report local visual quality. Best editing-configuration values are bold.}
\label{tab:main}
\end{table*}

\begin{figure*}
\centering
\includegraphics[width=\linewidth]{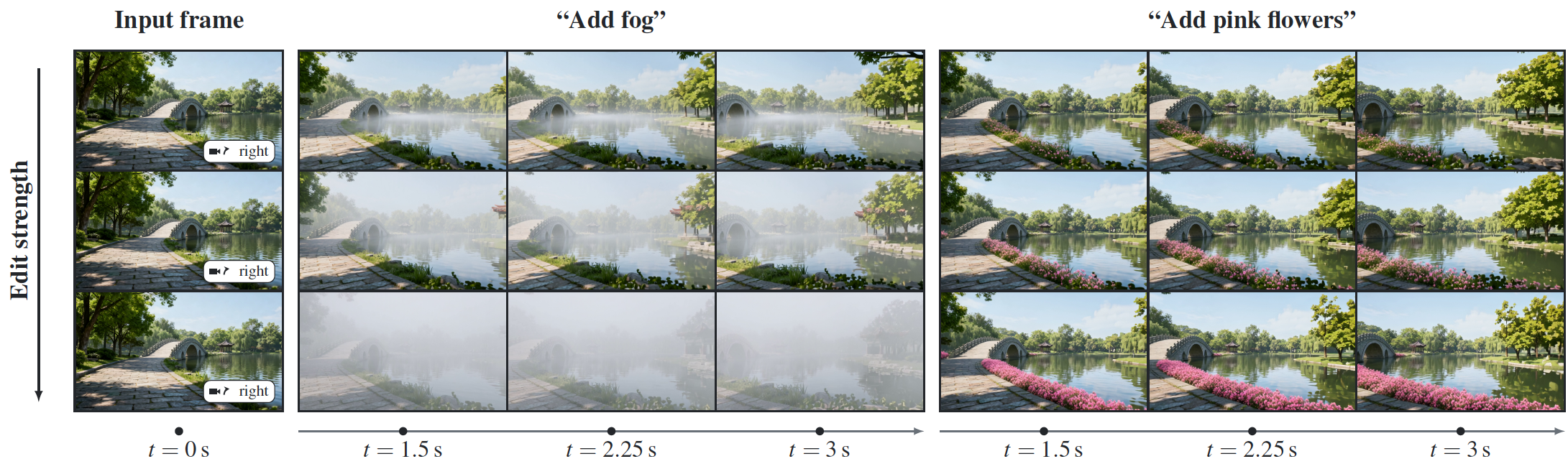}
\caption{\textbf{Prompt-controlled edit strength.} Starting from the same input view, stronger prompt wording produces denser fog and flower coverage from top to bottom. Columns show generated views at the indicated times during rightward camera motion.}
\label{fig:edit-strength}
\end{figure*}
\subsection{Experimental Setup}
\label{sec:experimental-setup}

\noindent \textbf{Implementation details.}
The distilled \WorldPlay{} backbone uses four denoising steps and generates four latent slices per chunk. Frames have resolution $832\times480$, and the panorama has resolution $2880\times1440$. For touched-slice selection, $\framegroup_0=\{0\}$ and $\framegroup_j=\{4j-3,\ldots,4j\}$ for $1\leq j<n$, giving $N=4(n-1)+1$. We use a stitching exponent $64$, a feathering floor $10^{-3}$, and a touched-slice threshold $\varepsilon=0.01$. We use Qwen Image 2.1 \cite{qwen2026image21} as the image model, with $40$ inference steps and a true classifier-free guidance scale of $4.0$. On a single NVIDIA H100, generating a 269-frame rollout takes about 205\,s, and each edit adds about 10s, roughly 5\% of the rollout time and comparable to generating one chunk.

\noindent \textbf{Evaluation cases and trajectory.}
We evaluate local and global editing cases along a prescribed camera trajectory, with 11.2\,s samples for WorldPlay~1.5 \cite{sun2025worldplay}. The camera first pans across the scene to build memory; an edit is issued while the target is visible, followed by a turn away and a return. The supplementary material (SM) gives the camera poses, edit timing, evaluation windows, and sampling rules.

\noindent \textbf{Comparisons.}
We compare \texttt{WorldShop} with prompt-only editing of WorldPlay~1.5~\cite{sun2025worldplay}, EditWorld~\cite{liao2026precise}, WorldPlay2-Fast~\cite{zhang2026worldplay2}, Zing-0.5~\cite{chen2026zing}, and Hy-Nomas~\cite{chen2026hy}. The prompt-only comparison keeps the backbone fixed to isolate the effect of modifying visual memory. A no-edit WorldPlay~1.5 control measures event detections without an editing intervention. To test generalization beyond WorldPlay~1.5, we also apply \texttt{WorldShop} to Matrix-Game~3.5~\cite{qian2026matrix}. Zing-0.5 turns more slowly under the prescribed commands, so we evaluate it in two settings: \emph{same duration}, using an 11.2\,s rollout, and \emph{same angles}, using the same commanded turns over a 31.9\,s rollout. Evaluation windows are defined by latent position to accommodate native frame-rate differences. The SM provides the sampling rules and camera diagnostics.

\noindent \textbf{Edit success.}
We evaluate edit success in three predefined temporal windows: \emph{After}, immediately following the edit; \emph{Away}, near the maximum turn away from the edit view; and \emph{Back}, during the return. We score \emph{Away} only for global edits to assess whether the change extends beyond the edit view. For each method and window, Qwen3-VL-235B-A22B-Instruct~\cite{qwen3technicalreport} answers WBench's event-adherence questions~\cite{ying2026wbenchcomprehensivemultiturnbenchmark}, given the last pre-edit frame, sampled window frames, and the requested event description. A window is successful when the judge confirms both that the requested change is visible and that its key details are correct. Each rate is the fraction of all cases of the corresponding edit type that succeed in that window.

\noindent \textbf{Scene preservation and quality.}
For local edits, we measure scene preservation using spatial LPIPS~\cite{zhang2018perceptual} between each edited continuation and its no-edit counterpart generated by the same method with the same seed. We compute scores over the \emph{Back} window, excluding detected bounding boxes of the edited and replaced objects. We interpret LPIPS alongside edit success, since an unchanged scene can have low discrepancy without applying the requested edit. We also evaluate video quality using WBench's suite, whose implementations follow VBench~\cite{huang2023vbench}. Table~\ref{tab:main} reports aesthetic (Aes.) and imaging (Img.) quality for local edits; the SM provides the complete local and global results for all seven metrics.

\begin{table}
\centering
\small
\setlength{\tabcolsep}{3pt}
\begin{tabular}{@{}lrrrr@{}}
\toprule
 & \multicolumn{2}{c}{Editing} & \multicolumn{2}{c}{Visual quality} \\
\cmidrule(lr){2-3}\cmidrule(lr){4-5}
Method & Top-1 & Top-2 & Top-1 & Top-2 \\
\midrule
WorldPlay~1.5 \cite{sun2025worldplay} (prompt only) & 4.6 & 11.1 & 8.5 & 17.1 \\
EditWorld \cite{liao2026precise} & 20.3 & 55.2 & 23.1 & 49.2 \\
WorldPlay2-Fast \cite{zhang2026worldplay2} & 5.8 & 14.4 & 7.6 & 20.4 \\
Hy-Nomas \cite{chen2026hy} & 16.6 & 32.3 & 17.3 & 31.9 \\
Zing-0.5 \cite{chen2026zing} & 5.1 & 11.4 & 7.6 & 17.1 \\
\midrule
\textbf{WorldShop (ours)} & \textbf{47.7} & \textbf{71.9} & \textbf{35.9} & \textbf{59.5} \\
\bottomrule
\end{tabular}
\caption{\textbf{Viewers select WorldShop most often for editing and visual quality.} Top-1 reports first-choice vote share; Top-2 reports selection in either the first or second position. Results use 51 participants; values are percentages, with the highest in bold.}
\label{tab:user-study}
\end{table}

\begin{table*}
\centering
\small
\setlength{\tabcolsep}{4pt}
\begin{tabular*}{\textwidth}{@{\extracolsep{\fill}}l ccc ccc cc@{}}
\toprule
 & \multicolumn{3}{c}{Local edits (100)} & \multicolumn{3}{c}{Global edits (100)} & \multicolumn{2}{c}{Quality (local)} \\
\cmidrule(lr){2-4} \cmidrule(lr){5-7} \cmidrule(lr){8-9}
Variant & After$\uparrow$ & Back$\uparrow$ & LPIPS$\downarrow$ & After$\uparrow$ & Away$\uparrow$ & Back$\uparrow$ & Aes.$\uparrow$ & Img.$\uparrow$ \\
\midrule
\multicolumn{9}{l}{\textbf{Extent of the memory update}} \\
Current view only & 92.0 & 74.0 & 0.145 & 85.0 & 39.0 & 44.0 & 0.695 & \textbf{0.697} \\
Recent memory only & 92.0 & 75.0 & \textbf{0.133} & 89.0 & 53.0 & 49.0 & \textbf{0.696} & \textbf{0.697} \\
All memory + first frame (ours) & \textbf{97.0} & \textbf{95.0} & 0.174 & \textbf{99.0} & \textbf{96.0} & \textbf{97.0} & 0.688 & 0.692 \\
\midrule
\multicolumn{9}{l}{\textbf{Handling pre-edit memory}} \\
Keep: append edited copy & 91.0 & 71.0 & 0.200 & 89.0 & 50.0 & 50.0 & \textbf{0.694} & \textbf{0.698} \\
Replace in place (ours) & \textbf{97.0} & \textbf{95.0} & \textbf{0.174} & \textbf{99.0} & \textbf{96.0} & \textbf{97.0} & 0.688 & 0.692 \\
Drop: restart from edited view & \textbf{97.0} & 94.0 & 0.381 & 98.0 & 95.0 & 96.0 & 0.683 & 0.678 \\
\bottomrule
\end{tabular*}
\caption{\textbf{Memory write-back ablations.} All variants reuse the standard \texttt{WorldShop} configuration's 200 cases, edited panoramas, masks, seed, and continuation noise. Top: vary the extent of the update; recent memory excludes the first chunk and first-frame condition. Bottom: keep the original memory and append edited observations, replace affected content in place, or restart from the edited view. Keep also retains the original first-frame condition. Best values within each group are bold.}
\label{tab:ablation}
\end{table*}

\subsection{Qualitative Results}
\label{sec:qualitative-editing}

We evaluate \texttt{WorldShop}'s ability to perform diverse editing operations while preserving the requested changes during continued exploration. Figure~\ref{fig:quali_samples} illustrates object replacement, insertion, removal, and global restyling across different scenes, with orange borders indicating the first view in which each edit becomes visible. Full videos are provided in the supplementary material. To examine edit persistence across viewpoints, Figure~\ref{fig:qualitative-comparison}(a) compares methods on a fine-grained editing task (``Make the red flags blue.''). \texttt{WorldShop} preserves the recolored flags when the camera returns to the castle, whereas competing methods exhibit incomplete recoloring or revert to the original appearance. We further investigate whether multiple edits can be applied sequentially while preserving earlier modifications. Figure~\ref{fig:qualitative-comparison}(b) demonstrates successive object modifications, insertion, and global restyling within a single rollout. The final view produced by \texttt{WorldShop} retains the previously recolored red bridge while adopting the requested Van Gogh-style appearance, whereas competing methods fail to reproduce the requested stylization. Finally, we examine whether the extent of an edit can be controlled through the strength of the editing instruction. Figure~\ref{fig:edit-strength} shows progressively stronger edits applied to the same initial scene under identical camera actions. Increasing the requested edit strength produces denser fog and greater flower coverage, with these differences persisting across subsequent views.

\subsection{Quantitative Results}
\label{sec:quantitative}

We compare \texttt{WorldShop} with prompt-only editing on the same WorldPlay~1.5 \cite{sun2025worldplay} backbone to assess whether updating visual memory improves edit success (Table~\ref{tab:main}). Prompt-only editing leaves stored observations unchanged and rarely produces the requested changes. \texttt{WorldShop} applies both edit types more reliably, achieves the highest \emph{Back} success among the compared systems, and maintains global appearance changes beyond the edit view, as reflected in \emph{Away} success.

To assess scene preservation, we compare with EditWorld ~\cite{liao2026precise}, an autoregressive model trained on annotated data to follow streaming edit instructions. \texttt{WorldShop} achieves higher local edit success and lower background LPIPS \cite{zhang2018perceptual} without additional world-model training. Prompt-only editing has lower LPIPS but rarely makes the requested change, so low discrepancy alone does not establish successful editing. Against the no-edit control, \texttt{WorldShop} retains similar local aesthetic and imaging quality, as well as temporal quality, as reported in the SM. Global appearance scores must be interpreted alongside success as these edits deliberately change the scene.

We test whether \texttt{WorldShop} is applicable across different  backbones such as WorldPlay~1.5 \cite{sun2025worldplay} to Matrix-Game~3.5 \cite{qian2026matrix} while keeping the editing procedure and evaluation cases fixed. Table ~\ref{tab:main} shows comparable local \emph{Back} success but lower global \emph{Back} success on Matrix-Game while still exceeding competing methods. Transfer is therefore strongest for local edits, while sustained global changes remain more dependent on the backbone.

\noindent \textbf{User study.}
We run a user study with 51 users, each answering 15 questions. Each question presents six videos for the same scene and edit, totaling   90 videos per participant. Participants select their first and second choices separately for \emph{editing}, judged by instruction adherence and preservation of unrelated content, and \emph{visual quality}, judged by sharpness, realism, and absence of flicker. We report Top-1 as the first-choice vote share and Top-2 as the rate of selection in either position.  Table~\ref{tab:user-study} shows that \texttt{WorldShop} leads both criteria in Top-1 and Top-2 selection, followed by EditWorld \cite{liao2026precise}. We provide further details  in the SM.

\subsection{Ablation Study}
\label{sec:memory-ablations}

We ablate memory write-back on WorldPlay~1.5, reusing the same cases, edited panoramas, masks, seed, and continuation noise. The top group in Table~\ref{tab:ablation} tests how much memory must be updated. \emph{Current view only} updates the latest generated chunk, while \emph{Recent memory only} updates all stored chunks except the first; both retain the original first-frame condition. The full method updates affected observations throughout memory and refreshes the first-frame condition when affected. Its higher \emph{Back} success, particularly for global edits, supports revising early memory and first-frame conditioning together.

The bottom group in Table~\ref{tab:ablation} tests how to handle pre-edit observations. \emph{Keep} retains them and appends edited copies; \emph{Replace} updates affected observations in place; \emph{Drop} discards the history and restarts from the last edited memory frame. Replace achieves higher \emph{Back} success than Keep and lower local background LPIPS than both alternatives. Drop has comparable \emph{Back} success, but the trajectory returns to its retained edit view and does not test retention of earlier regions outside that view. These results favor replacement for scene preservation on this trajectory. Please see SM for   additional ablations including image-editing backbones.

\section{Limitations and Broader Impact}

WorldShop is training-free, which brings both benefits and limitations. Because it operates on a frozen world model, it inherits the backbone's failure modes and biases, which may underrepresent some scenes, cultures, or styles. Edit quality is likewise bounded by the external image editor, since a poorly harmonized edited panorama yields a poorly integrated edit.

In terms of broader impact, WorldShop lets users edit scenes produced by interactive world models with text instructions, and keeps these edits consistent as the camera moves away and returns. This can lower the cost of creating and iterating on virtual environments for games, film previsualization, virtual reality, and education, where artists today must regenerate or manually rebuild a scene to change it. Consistent, editable worlds may also help produce varied simulation environments for training and testing embodied agents and robots. Like other generative video tools, however, WorldShop could be misused to create realistic but fabricated footage, for example inserting objects or events into a scene to mislead viewers. Our method inherits the safety filters of the underlying world models and image editors; nonetheless, edited outputs should be clearly identified as synthetic.

\section{Conclusion}
 We presented \WorldShop{}, a training-free framework for editing previously generated content during interactive world exploration. By constructing a unified panorama from overlapping memory observations and writing the resulting edits back into the model's latent memory, \WorldShop{} enables changes to persist across camera motion and revisits. On WorldPlay~1.5, our method achieves 97\% local and 99\% global edit success immediately after editing, and 95\% and 97\% on revisited views, substantially outperforming existing baselines while preserving the surrounding scene. Our study highlights the potential of memory editing to transform interactive world models from environments users can explore into worlds they can also modify.

\begin{ack}
This work is supported by the National Science Foundation under Grant No.\ 2543524. We also gratefully acknowledge \href{https://fal.ai}{fal.ai} for providing compute support.
\end{ack}

{
    \small
    \bibliographystyle{ieeenat_fullname}
    \bibliography{main}
}
\clearpage

\setcounter{page}{1}
\maketitlesupplementary

\renewcommand{\thefigure}{A\arabic{figure}}
\renewcommand{\thetable}{A\arabic{table}}
\setcounter{figure}{0}
\setcounter{table}{0}
\setcounter{section}{0}

\section*{Table of Contents}
\startcontents[appendix]
\printcontents[appendix]{l}{1}{\setcounter{tocdepth}{2}}
\clearpage %

\section{Additional Details}

\subsection{Main Experiment Protocol}
\label{sm:protocol}

\paragraph{Camera poses and edit timing.}
All cases follow the same camera route, written as WorldPlay 1.5 action commands where each command unit moves the
camera for one latent (4 frames): \texttt{left-8, right-7; right-26, left-26}. The route spans 68 latents
(269 frames, 11.2\,s at 24\,fps). The camera first looks to the side and back to build memory. The edit is issued at
latent 16, facing the start view, while the target is visible. The camera then turns away from the edit view and
returns to it. Every method receives the same input image (center-cropped to its aspect ratio), caption, route, edit
point and edit text, and all methods use seed 1. WorldShop edits the memory panorama with Qwen-Image-2.1 and
writes it back into the memory latents, keeping the caption unchanged. The prompt-only baseline starts from the same
memory state, so its frames before the edit are identical, and switches the text prompt to the caption plus the event
description at the edit.

\paragraph{Evaluation windows.}
Windows are defined by latent position, so methods with different native frame rates (24\,fps for the WorldPlay
family, Zing-0.5 and Hy-Nomas; 16\,fps for EditWorld and WorldPlay2-Fast) are compared at the same point of the
route. The \textbf{After} window covers latents 16--27: the edited content is on screen and the camera begins to turn.
The \textbf{Away} window covers latents 36--47, where the camera is turned farthest from the edit view; for global
edits, this region is first seen after the edit. The \textbf{Back} window covers latents 58--67, when the camera has
returned to the edit view. Zing-0.5 turns more slowly under the same commands. In the same-angle setting, each of its
rotations is stretched to cover the route's angles (192 latents, 31.9\,s, edit at latent 44), and the windows are
placed at the corresponding points of that route: 12 latents after the edit, around the far end of the turn away,
and the last 10 latents.

\paragraph{Sampling rules.}
In each window, the judge receives the last frame before the edit followed by the window's frames sampled at 3\,fps
on the shared latent grid, together with the event description. It answers WBench's five event-adherence
questions with Yes or No. A window counts as a success when the requested change is visible (Q2) and its key details
are correct (Q4). Local edits are scored in the After and Back windows, and global edits in all three. The no-edit
WorldPlay 1.5 videos receive the same questions as a false-positive control. Preservation, computed for local edits,
compares each video with the same method's no-edit run under the same seed at 2\,fps, using LPIPS outside the Grounding DINO boxes of the added and replaced objects.

\subsection{User Study Details}
\label{sec:userstudy}

\begin{figure}[t]
  \centering
  \includegraphics[width=\linewidth]{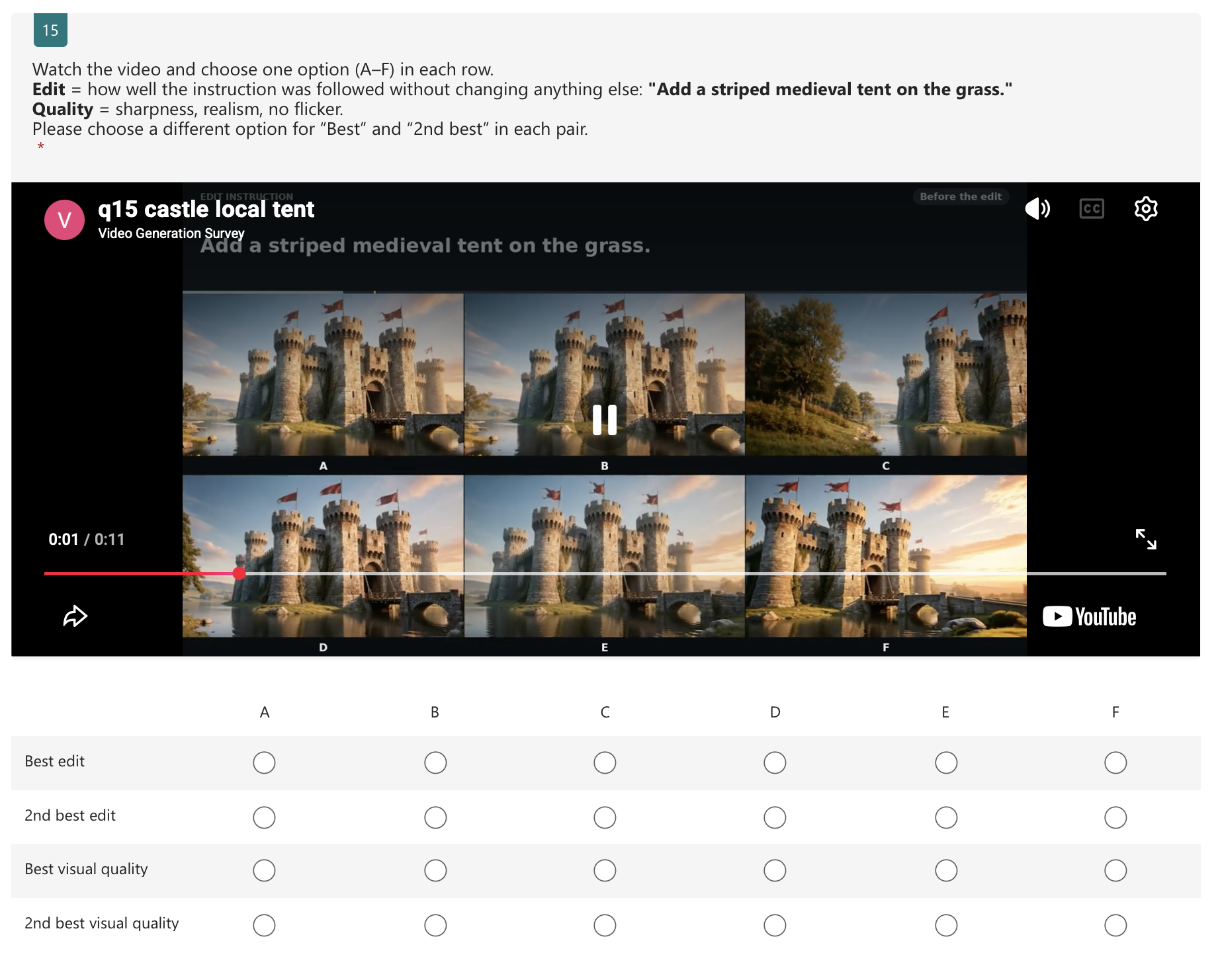}
  \caption{\textbf{User study interface.} Each question shows the edit
  instruction and the six anonymized results (A--F),
  followed by best and second-best selections for editing and visual
  quality.}
  \label{fig:userstudy}
\end{figure}

We recruited 51 participants through Prolific, compensated in line with
Prolific's fair pay guidelines. Each participant answered 15 questions,
each covering a different scene and edit instruction. Each question embeds
a single video above its rating questions. The video first shows the edit
instruction and the six edited
results arranged in a $2\times3$ grid labelled A--F and played in sync. Method
identities are hidden, and methods are assigned to grid positions at
random. Screenshots of the rating interface are shown in
Fig.~\ref{fig:userstudy}.

Each question shows the following instructions, verbatim:

\begin{quote}
\itshape
Watch the video and choose one option (A--F) in each row.\\
\textbf{Edit} = how well the instruction was followed without changing
anything else: ``[edit instruction].''\\
\textbf{Quality} = sharpness, realism, no flicker.\\
Please choose a different option for ``Best'' and ``2nd best'' in each pair.
\end{quote}

Below the video, a grid with one column per option (A--F) asks participants
to answer four rows:
\begin{enumerate}
  \item Best edit
  \item 2nd best edit
  \item Best visual quality
  \item 2nd best visual quality
\end{enumerate}
Each row accepts exactly one option, and all rows are required. The edit
instruction differs per question; for example, the question in
Fig.~\ref{fig:userstudy} uses ``Add a striped medieval tent on the grass.''

For each method, Top-1 is the fraction of all responses in which it was
chosen as best. Top-2 is the fraction of responses in which it was chosen
as best or second best; responses that selected the same option as both
best and second best are not counted toward Top-2 for that option.

\section{Additional Results}
\label{sec:supp_additional}
We provide additional examples of the local and global edits from our main
experiments, for WorldShop on both WorldPlay~1.5 and Matrix-Game~3.5 (see the
\emph{Additional Results} videos). Local edits insert, replace, or remove an
object in a region the camera has already seen; global edits change the
appearance of the whole scene, such as its time of day, weather, or style.

\cref{tab:quality} reports WBench video-quality scores for the main
experiments. The unedited rollout (same seed) serves as a reference; WorldPlay~1.5
with only the text prompt changed scores almost identically to it, as it
largely leaves the scene unchanged. For local edits, WorldShop stays close to
the unedited rollout on all metrics (\eg, $0.949$ vs.\ $0.957$ background
consistency and $0.929$ vs.\ $0.931$ temporal flicker), indicating that
writing the edit into memory does not degrade video quality. Global edits lower the imaging-quality, HPSv3, and background-consistency
scores, which is expected since restyling substantially changes the
appearance of the entire scene partway through the video. 

\paragraph{Diverse generation.}
Given the same starting image, camera path and seed, a world model produces the same scene every time, and changing
the text prompt has little effect on content it has already generated. WorldShop instead lets a user produce several
versions of one world by applying different edits to the same memory. For example, we add different boats to a lake
(a red rowboat, a wooden canoe, an aluminium rowboat, and a rowboat with oars) and replace a horse in a stable with a
black, white, spotted, or palomino horse. Each version stays in place and keeps its appearance as the camera moves. In
comparison, prompting WorldPlay~1.5 with the same descriptions from the first frame leaves the horse brown in all four
videos and adds only small, generic boats in the distance (videos in the SM).

\begin{table*}[!ht]
\centering
\small
\setlength{\tabcolsep}{4pt}
\begin{tabular*}{\textwidth}{@{\extracolsep{\fill}}l ccccccc@{}}
\toprule
Method & Aes.$\uparrow$ & Img.$\uparrow$ & HPSv3$\uparrow$ & Flicker$\uparrow$ & Motion$\uparrow$ & Dynamic$\uparrow$ & Bg.\ cons.$\uparrow$ \\
\midrule
\multicolumn{8}{l}{\emph{Local edits}} \\
No edit (WorldPlay~1.5, same seed) & 0.697 & 0.696 & 0.832 & 0.931 & 0.975 & 1.000 & 0.957 \\
WorldPlay~1.5, prompt only & 0.697 & 0.697 & 0.832 & 0.931 & 0.974 & 1.000 & 0.957 \\
\textbf{WorldShop (ours)} & 0.688 & 0.692 & 0.805 & 0.929 & 0.976 & 1.000 & 0.949 \\
\textbf{WorldShop on Matrix-Game~3.5} & 0.685 & 0.700 & 0.809 & 0.914 & 0.980 & 1.000 & 0.921 \\
\midrule
\multicolumn{8}{l}{\emph{Global edits}} \\
No edit (WorldPlay~1.5, same seed) & 0.697 & 0.696 & 0.832 & 0.931 & 0.975 & 1.000 & 0.957 \\
WorldPlay~1.5, prompt only & 0.697 & 0.698 & 0.831 & 0.931 & 0.975 & 1.000 & 0.958 \\
\textbf{WorldShop (ours)} & 0.667 & 0.631 & 0.713 & 0.934 & 0.975 & 1.000 & 0.899 \\
\textbf{WorldShop on Matrix-Game~3.5} & 0.666 & 0.666 & 0.761 & 0.918 & 0.980 & 1.000 & 0.892 \\
\bottomrule
\end{tabular*}
\caption{\textbf{Video-quality results.} WBench video-quality scores are computed per video and averaged over 100 local or 100 global edited videos per method.}
\label{tab:quality}
\end{table*}

\section{Generalization to Trajectories with Camera Translation}
\label{app:pose_generalization}

Our main experiments use memory trajectories made of camera rotations, for which the shared-center assumption holds. We also apply \texttt{WorldShop} without modification to trajectories in which the camera translates before turning, so that the memory contains observations from different camera positions. Camera rotations are estimated from the decoded frames as before, and camera centers are treated as coincident, so these observations are fused in a single panorama. Because the high exponent in the weights $w_i$ lets the most central view dominate each direction, each panorama pixel is drawn largely from a single observation, which keeps the construction usable when the shared-center assumption is violated. As shown in the supplementary videos (\emph{Generalization to Trajectories with
Camera Translation}), the edit is written to the correct location in memory:
when the camera turns back to the edited region, the world model regenerates
the edited content rather than reverting to the original scene.

\section{Ablations}

\begin{table}[t]
\centering
\small
\setlength{\tabcolsep}{4pt}
\begin{tabular}{@{}l cc ccc cc@{}}
\toprule
 & \multicolumn{2}{c}{Local edits (50)} & \multicolumn{3}{c}{Global edits (50)} & \multicolumn{2}{c}{Quality (local)} \\
\cmidrule(lr){2-3} \cmidrule(lr){4-6} \cmidrule(lr){7-8}
Editor & Back$\uparrow$ & LPIPS$\downarrow$ & After$\uparrow$ & Away$\uparrow$ & Back$\uparrow$ & Aes.$\uparrow$ & Img.$\uparrow$ \\
\midrule
No edit      & 2.0  & --    & 14.0 & 14.0 & 20.0 & 0.660 & 0.673 \\
\midrule
Qwen     & 98.0 & 0.082 & 98.0 & 94.0 & 96.0 & 0.661 & 0.673 \\
FLUX            & 94.0 & 0.086 & 94.0 & 96.0 & 94.0 & 0.659 & 0.672 \\
\bottomrule
\end{tabular}
\caption{\textbf{WorldShop with two panorama editors.} We replace
Qwen-Image-2.1 (Qwen) with FLUX.1 Kontext (FLUX) on 50 local and 50
global edits. Edit success (\%) is judged by Gemma~4 31B-it.}
\label{tab:flux}
\end{table}

\subsection{Image editor.}
We replace Qwen-Image-2.1 with FLUX.1 Kontext on 50 local and 50 global edits, with the same memories and
seeds, and score both with Gemma 4 31B-it as the judge. As shown in Table~\ref{tab:flux},
the two editors give similar results: local Back success is 98\% with Qwen-Image-2.1 and 94\% with Kontext, and global
success stays between 94\% and 98\% in every window for both. Preservation (LPIPS 0.082 vs.\ 0.086) and local video
quality are also nearly the same. This suggests that the write-back is not tied to one editor: panorama edits from any capable image editing model can be written back into memory.

\subsection{VLM judge.}
Edit success in the main paper is judged by Qwen3-VL-235B-A22B-Instruct. To check that our conclusions do not depend
on this choice, we re-judge the same videos with two other judges: a
$30\times$ smaller model from the same family, Qwen3-VL-8B-Instruct, and
a model from a different family, Gemma~4 31B-it. Both use the same WBench
event questions, windows, and frames
(Tables~\ref{tab:judge_main}--\ref{tab:judge_gemma4_31b}). The judges
agree closely with the main judge. The ranking of methods is nearly
unchanged (Kendall $\tau$ of 0.89--1.00 for Qwen3-VL-8B and 0.93--1.00
for Gemma~4 over the five columns), and the answers to the two success
questions match 94--95\% of the time (Cohen's $\kappa$ of 0.88--0.91).
Under every judge, a WorldShop variant scores highest in every column,
EditWorld is the strongest baseline, and the unedited video is judged
successful in at most 7\% of cases. The memory ablations also follow the
same pattern under all three judges. Writing only the current view or
recent memory, or keeping the old memory instead of replacing it, mainly
hurts global Away and Back (39--59\% versus 95--100\% for the full
method). Dropping the old memory and restarting from the edited view
stays close to the full method.

\begin{table*}[t]
\centering
\small
\setlength{\tabcolsep}{4pt}
\begin{tabular}{l cc ccc}
\toprule
\multicolumn{6}{l}{\emph{Judge: Qwen3-VL-235B (main results)}} \\
\midrule
 & \multicolumn{2}{c}{Local (100)} & \multicolumn{3}{c}{Global (100)} \\
\cmidrule(lr){2-3} \cmidrule(lr){4-6}
Method & After$\uparrow$ & Back$\uparrow$ & After$\uparrow$ & Away$\uparrow$ & Back$\uparrow$ \\
\midrule
No edit (WorldPlay~1.5, same seed) & 0.0 & 0.0 & 3.0 & 3.0 & 4.0 \\
\midrule
WorldPlay~1.5, prompt only & 1.0 & 4.0 & 3.0 & 4.0 & 3.0 \\
EditWorld & 80.0 & 86.0 & 38.0 & 74.0 & 75.0 \\
WorldPlay2-Fast & 18.0 & 25.0 & 4.0 & 6.0 & 4.0 \\
Zing-0.5 (same duration) & 6.0 & 5.0 & 3.0 & 4.0 & 3.0 \\
Zing-0.5 (same angles) & 4.0 & 34.0 & 1.0 & 3.0 & 3.0 \\
Hy-Nomas & 47.0 & 39.0 & 17.0 & 30.0 & 10.0 \\
\midrule
\textbf{WorldShop (ours)} & \textbf{97.0} & \textbf{95.0} & \textbf{99.0} & \textbf{96.0} & \textbf{97.0} \\
\textbf{WorldShop on Matrix-Game~3.5} & \textbf{97.0} & 94.0 & 95.0 & 75.0 & 82.0 \\
\midrule
\multicolumn{6}{l}{\emph{Memory ablations of WorldShop}} \\
Write: current view only & 92.0 & 74.0 & 85.0 & 39.0 & 44.0 \\
Write: recent memory only & 92.0 & 75.0 & 89.0 & 53.0 & 49.0 \\
Evict: keep old memory & 91.0 & 71.0 & 89.0 & 50.0 & 50.0 \\
Evict: drop, restart from edited view & 97.0 & 94.0 & 98.0 & 95.0 & 96.0 \\
\bottomrule
\end{tabular}
\caption{Edit success (\%) judged by Qwen3-VL-235B-A22B-Instruct (FP8), the judge of the main paper table, the same numbers as there, with the memory ablations, for comparison with the other judges (success: the judge sees the event and its key details). Zing (same angles) is judged on its own, longer route.}
\label{tab:judge_main}
\end{table*}

\begin{table*}[t]
\centering
\small
\setlength{\tabcolsep}{4pt}
\begin{tabular}{l cc ccc}
\toprule
\multicolumn{6}{l}{\emph{Judge: Qwen3-VL-8B}} \\
\midrule
 & \multicolumn{2}{c}{Local (100)} & \multicolumn{3}{c}{Global (100)} \\
\cmidrule(lr){2-3} \cmidrule(lr){4-6}
Method & After$\uparrow$ & Back$\uparrow$ & After$\uparrow$ & Away$\uparrow$ & Back$\uparrow$ \\
\midrule
No edit (WorldPlay~1.5, same seed) & 0.0 & 0.0 & 7.0 & 7.0 & 7.0 \\
\midrule
WorldPlay~1.5, prompt only & 2.0 & 2.0 & 7.0 & 7.0 & 7.0 \\
EditWorld & 76.0 & 83.0 & 32.0 & 79.0 & 80.0 \\
WorldPlay2-Fast & 20.0 & 27.0 & 11.0 & 12.0 & 11.0 \\
Zing-0.5 (same duration) & 3.0 & 5.0 & 7.0 & 9.0 & 7.0 \\
Zing-0.5 (same angles) & 3.0 & 30.0 & 7.0 & 7.0 & 13.0 \\
Hy-Nomas & 38.0 & 39.0 & 24.0 & 33.0 & 22.0 \\
\midrule
\textbf{WorldShop (ours)} & 94.0 & \textbf{94.0} & \textbf{98.0} & \textbf{97.0} & \textbf{97.0} \\
\textbf{WorldShop on Matrix-Game~3.5} & \textbf{95.0} & 89.0 & 96.0 & 81.0 & 85.0 \\
\midrule
\multicolumn{6}{l}{\emph{Memory ablations of WorldShop}} \\
Write: current view only & 91.0 & 70.0 & 84.0 & 46.0 & 50.0 \\
Write: recent memory only & 90.0 & 69.0 & 91.0 & 56.0 & 54.0 \\
Evict: keep old memory & 88.0 & 69.0 & 92.0 & 52.0 & 54.0 \\
Evict: drop, restart from edited view & 96.0 & 90.0 & 98.0 & 96.0 & 97.0 \\
\bottomrule
\end{tabular}
\caption{Edit success (\%) judged by Qwen3-VL-8B-Instruct (the same family, 30$\times$ smaller): the same WBench event questions, windows and frames as Table~\ref{tab:judge_main}, on the same videos (success: the judge sees the event and its key details). Against the judge of Table~\ref{tab:judge_main}: the methods are ranked alike (Kendall $\tau$ 0.89--1.00 over the five columns), and the answers to the two success questions agree 95\% and 95\% of the time (Cohen's $\kappa$ 0.91 and 0.89). Zing (same angles) is judged on its own, longer route.}
\label{tab:judge_qwen3vl8b}
\end{table*}

\begin{table*}[t]
\centering
\small
\setlength{\tabcolsep}{4pt}
\begin{tabular}{l cc ccc}
\toprule
\multicolumn{6}{l}{\emph{Judge: Gemma~4 31B}} \\
\midrule
 & \multicolumn{2}{c}{Local (100)} & \multicolumn{3}{c}{Global (100)} \\
\cmidrule(lr){2-3} \cmidrule(lr){4-6}
Method & After$\uparrow$ & Back$\uparrow$ & After$\uparrow$ & Away$\uparrow$ & Back$\uparrow$ \\
\midrule
No edit (WorldPlay~1.5, same seed) & 1.0 & 1.0 & 3.0 & 3.0 & 3.0 \\
\midrule
WorldPlay~1.5, prompt only & 4.0 & 6.0 & 3.0 & 4.0 & 3.0 \\
EditWorld & 85.0 & 85.0 & 53.0 & 81.0 & 82.0 \\
WorldPlay2-Fast & 25.0 & 28.0 & 8.0 & 10.0 & 11.0 \\
Zing-0.5 (same duration) & 12.0 & 7.0 & 3.0 & 6.0 & 3.0 \\
Zing-0.5 (same angles) & 12.0 & 38.0 & 2.0 & 3.0 & 7.0 \\
Hy-Nomas & 49.0 & 39.0 & 30.0 & 30.0 & 20.0 \\
\midrule
\textbf{WorldShop (ours)} & 97.0 & 95.0 & \textbf{100.0} & \textbf{100.0} & \textbf{100.0} \\
\textbf{WorldShop on Matrix-Game~3.5} & \textbf{98.0} & \textbf{97.0} & 98.0 & 86.0 & 90.0 \\
\midrule
\multicolumn{6}{l}{\emph{Memory ablations of WorldShop}} \\
Write: current view only & 91.0 & 74.0 & 75.0 & 48.0 & 46.0 \\
Write: recent memory only & 92.0 & 74.0 & 89.0 & 59.0 & 59.0 \\
Evict: keep old memory & 90.0 & 71.0 & 90.0 & 55.0 & 57.0 \\
Evict: drop, restart from edited view & 97.0 & 95.0 & 100.0 & 98.0 & 99.0 \\
\bottomrule
\end{tabular}
\caption{Edit success (\%) judged by Gemma~4 31B-it (Google): the same WBench event questions, windows and frames as Table~\ref{tab:judge_main}, on the same videos (success: the judge sees the event and its key details). Against the judge of Table~\ref{tab:judge_main}: the methods are ranked alike (Kendall $\tau$ 0.93--1.00 over the five columns), and the answers to the two success questions agree 95\% and 94\% of the time (Cohen's $\kappa$ 0.90 and 0.88). Zing (same angles) is judged on its own, longer route.}
\label{tab:judge_gemma4_31b}
\end{table*}

\subsection{Panorama vs.\ per-latent editing.}
\begin{figure*}[p]
  \centering
  \includegraphics[height=0.9\textheight,keepaspectratio]{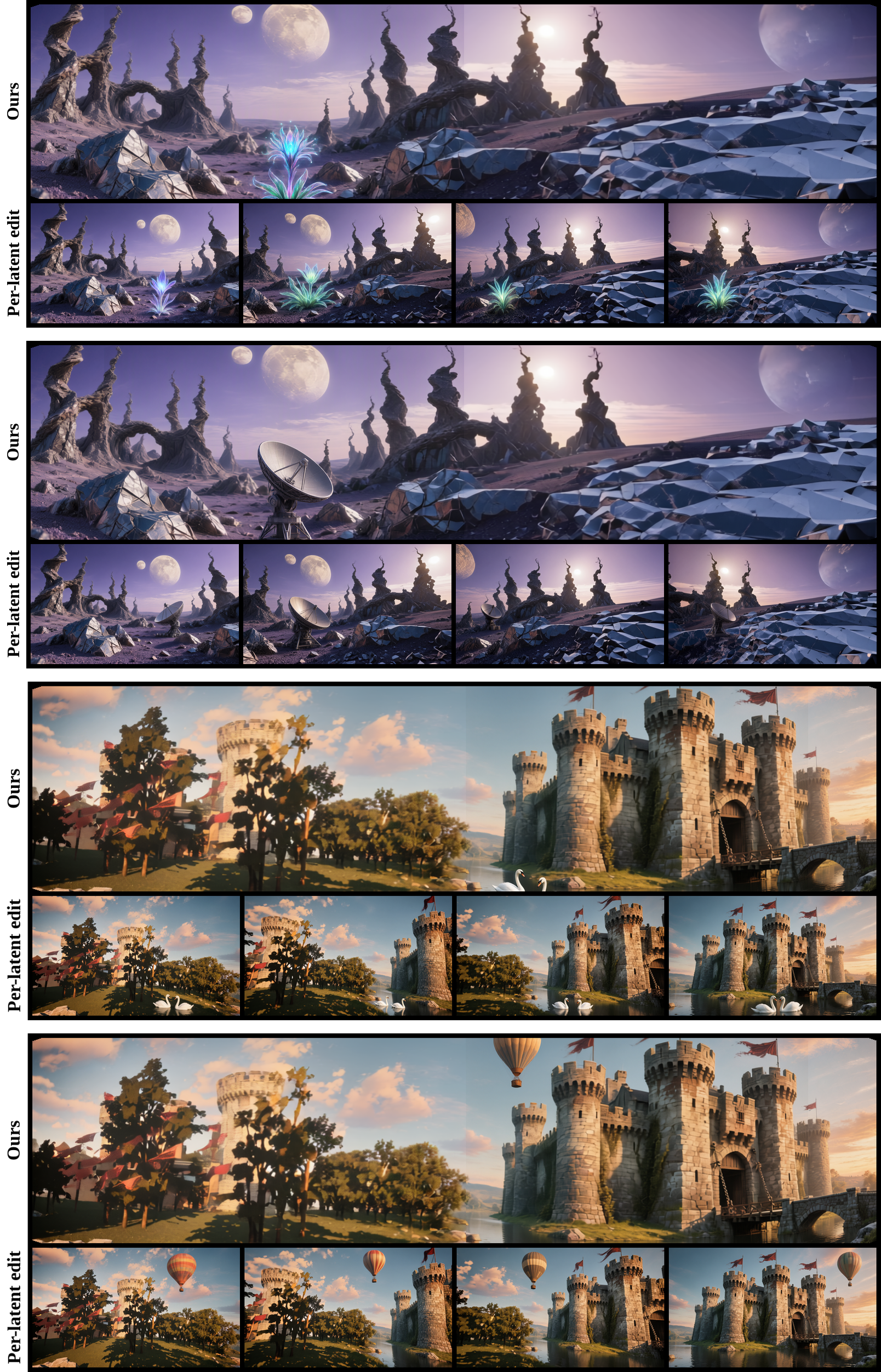}
  \caption{\textbf{Shared panorama vs.\ per-latent editing.}
  For each edit, the top row (\emph{Ours}) shows the part of the edited panorama
  covered by the memory: the edit is made once and every memory latent is written
  back from this single image. The bottom row (\emph{Per-latent edit}) shows four
  of the 42 memory frames, evenly spaced along the camera turn, each edited
  separately with the same instruction and the same editor (Qwen-Image-2.1).
  Editing frames independently produces a different object in each frame,
  with changing appearance, position and count, whereas the shared panorama
  gives one consistent object. The resulting rollouts are shown side by side
  in the supplementary videos.}
  \label{fig:supp_perlatent}
\end{figure*}

A straightforward alternative to editing the shared panorama is to edit the frame of
each memory latent separately and write each one back on its own.
\cref{fig:supp_perlatent} compares the two on four local edits, using the same
instruction, editor, and camera path. Because the editor runs independently on
each frame, nothing ties the results together: the alien plant switches from a
purple flower to a green succulent, the satellite dish changes shape and
position, the swans move along the moat, and the balloon changes position and
pattern from one frame to the next. Written into memory, these conflicting
versions give the world model no single object to reproduce. When the camera
returns to the edited region, the rollout shows duplicated or inconsistent
objects (see the \emph{Ablations} videos). Editing the panorama once gives one
object that every latent agrees on, so the edit stays consistent as the camera
moves. It is also much cheaper: the panorama is edited with a single editor
call, whereas per-latent editing needs one call per memory latent (42 here),
about $40\times$ the editing time.

\section{Robustness and Limitations}
\label{sec:supp_robust_limits}

\subsection{Robustness of the Mask and Editor}
\label{sec:supp_robustness}
WorldShop writes a local edit back into memory through a soft mask built from
Grounding DINO detections of the edited object (and of the object it replaces).
The edit therefore depends on the editor changing the right region and on the
detector finding it. We test both in three settings, shown in the
\emph{Robustness} videos of the supplementary webpage; all four examples use
Qwen-Image-2.1 as the editor.
\emph{Small objects.} ``Add a small glowing crystal shard on the ground.'' and
``Add a small flower pot beside a door.'' insert objects that cover only a few
latent cells. The detector still finds them, and they stay in place for the
rest of the rollout rather than fading out.
\emph{Multiple instances.} ``Replace only the nearest street light with a
vintage lamp post. Keep the other street lights unchanged.'' asks for one of
several identical objects to be changed. Only the nearest light is replaced,
and the others stay unchanged when the camera passes them again.
\emph{Ambiguous term.} In the lake scene, the instruction and detector query
say ``house'' for what is actually a pavilion. The detector still finds the
pavilion, and the wooden hut that replaces it stays consistent through the
rollout.

\subsection{Failure Cases}
\label{sec:supp_failures}
Since WorldShop relies on the image editor for the edit itself, it can inherit
the editor's mistakes: an implausible edit is reproduced faithfully and kept
consistent for the rest of the rollout. The \emph{Failure Cases} videos show
this with FLUX.1 Kontext. For ``Add a deer on the snow.'', the editor places
the deer on the snow-covered cabin roof rather than on the ground, which
satisfies the prompt literally but is not physically plausible. For ``Add a
striped beach umbrella on the beach.'', it places the umbrella in an
unrealistic spot beside the road. For ``Replace one of the cottages with a
white lighthouse.'', the editor does not remove the cottage but inserts the
lighthouse through its middle, leaving parts of the cottage's roof and walls
on both sides of the tower. In these cases, WorldShop keeps the edit where the
editor put it, so the error comes from the editor rather than from the memory;
a stronger editor could avoid them. Another failure comes from the edit
spreading beyond its target: with Qwen-Image-2.1, for ``Paint only the roof of
the rightmost house green. Keep the other roofs unchanged.'', the roof of the
house behind it also turns green.

\end{document}